\documentclass[sigconf, 10pt]{acmart}
\AtBeginDocument{%
  }

\setcopyright{acmlicensed}

\copyrightyear{2026}
\acmYear{2026}
\setcopyright{cc}
\setcctype{by}
\acmConference[HumanSys '26]{The 4th International Workshop on Human-Centered Sensing, Modeling, and Intelligent Systems}{October 26--30, 2026}{Austin, TX, USA}
\acmBooktitle{The 4th International Workshop on Human-Centered Sensing, Modeling, and Intelligent Systems (HumanSys '26), October 26--30, 2026, Austin, TX, USA}
\acmDOI{10.1145/3842436.3843801}
\acmISBN{979-8-4007-2959-1/2026/10}

\usepackage{tikz}
\usepackage[utf8]{inputenc}
\usepackage[normalem]{ulem}
\usepackage{subcaption}
\usepackage{tabularx}
\usepackage{colortbl}
\newcommand{\best}[1]{\cellcolor{green!20}#1}
\newcommand{\name}{\textsc{RadarAgent}}
\newcommand{\baseline}{{RadarLLM}}

\begin{document}

\title{\name{}: Agentic Tool Utilization for Radar-to-Language Understanding}


\author{Shuang He}
\affiliation{%
  \institution{Cornell Tech}
  \city{New York}
  \state{New York}
  \country{USA}
}
\email{sh2646@cornell.edu}

\author{Yixuan Gao}
\affiliation{%
  \institution{Cornell Tech}
  \city{New York}
  \state{New York}
  \country{USA}
}
\email{yixuan@cs.cornell.edu}
\orcid{0000-0003-1778-3104}


\author{Rajalakshmi Nandakumar}
\affiliation{%
  \institution{Cornell Tech}
  \city{New York}
  \state{New York}
  \country{USA}
}
\email{rajalakshmi.nandakumar@cornell.edu}
\orcid{0000-0002-1601-148X}




\renewcommand{\shortauthors}{He et al.}

\begin{abstract}
MmWave radar senses human motion without recording appearance or identity, which makes it attractive for privacy-aware applications. However, its raw point clouds and signal-level features are hard for people to read. Existing radar-language models make such data queryable by training a radar tokenizer aligned to a language model, at the cost of specialized pipelines, paired data, and architecture-specific engineering. We present \name{}, an agentic framework that exposes radar processing as callable tools and lets a foundation model reason over them to describe motion in natural language, with no radar-token pretraining. In HumanML3D-style motion captioning, it exceeds the \baseline{} baseline on key semantic metrics across several backbones, improving ROUGE-L from 36.0 to 39.6 and BERTScore from 83.3 to 90.7, and tool calling clearly outperforms flat feature prompting.
\end{abstract}

\maketitle
\section{Introduction}
\label{sec:introduction}

Millimeter-wave (mmWave) radar is becoming an important modality for human-centered computing. It captures motion, activity patterns, and physiological signals~\cite{vilesov2022blending} without recording appearance or identity, which makes it attractive for privacy-aware applications such as smart homes, healthcare monitoring, elder care, and rehabilitation~\cite{mmwave_sensing_survey}. As these sensors are deployed at scale, they would produce large volumes of data that are not human-readable: point clouds, range-Doppler maps, and signal-level features that require expertise to interpret. Making such data useful calls for natural-language interfaces, so that a physician can ask whether a rehabilitation motion was performed correctly, a caregiver can summarize unusual nighttime movement, or an operator can search a radar archive without inspecting raw point clouds. The challenge is to recognize activities and also make sensing data accessible through language.

Recent radar-language foundation models pursue this goal by aligning radar with language through learned feature tokenizers or specialized multimodal representations~\cite{radarlmm}. This connects radar sensing to the progress of large language models, but it carries real costs: radar tokenization and multimodal pretraining require specialized pipelines and substantial data, the learned representations are tied to a particular architecture, and the internal alignment is hard to inspect when the model fails. These properties make such systems difficult to scale across tasks, datasets, and foundation-model backbones.

We propose \name{}, an agentic framework for natural-language understanding of mmWave radar data. It exposes radar processing and motion analysis as callable tools, and a foundation model acts as a controller that loads sequences, extracts features, analyzes joint motion, retrieves related examples, and synthesizes the evidence into a natural-language response. This turns radar-language understanding from a representation-learning problem into a modular, tool-grounded reasoning problem, so the same tools pair with different open-source or API backbones, and intermediate outputs remain inspectable. As a first step toward broader querying, the current system targets radar-based motion captioning: given a motion sequence, it generates a concise HumanML3D-style~\cite{Guo_2022_CVPR} description, providing a controlled benchmark for whether the agent can translate radar evidence into language.

Across multiple backbones, tool configurations, and training settings, \name{} matches or exceeds the \baseline{} baseline on key semantic metrics without radar-token pretraining: with Qwen3-1.7B it raises ROUGE-L from 36.0 to 39.6 and BERTScore from 83.3 to 90.7 over the reported \baseline{} numbers. Active tool use matters as much as the backbone: switching Gemini from flat feature prompting (2.0 Flash) to native tool-calling (2.5 Pro) improves ROUGE-L from 26.3 to 36.5 and METEOR from 18.5 to 25.7. Our experiments also surface an evaluation challenge: a no-tool baseline with no access to radar attains strong ROUGE and BLEU, showing that standard captioning metrics can reward plausible but ungrounded descriptions, while tool use improves semantic-similarity metrics, raising SimCSE from 53.2 to 58.6 and CIDEr from 0.19 to 0.29. This motivates a grounding-centered view of radar-language evaluation and positions agentic foundation-model systems as a scalable and interpretable path toward natural-language interfaces for privacy-aware radar sensing.

\section{Related Work}
\label{sec:related_work}

\label{subsec:rw_radar_language}
Recent work connects radar to language by training model that maps radar signals to a language space. \baseline{} learns a motion-guided radar tokenizer with a vector-quantized autoencoder and couples it to a fine-tuned T5 decoder, producing motion captions from point-cloud sequences~\cite{radarlmm}. HoloLLM fine-tunes a multisensory model end to end, injecting radar and other modalities into a language model through a learned projector~\cite{holollm}. mmExpert pairs a synthetic-data generation pipeline with a LoRA-tuned multimodal model for micro-Doppler captioning and question answering~\cite{mmexpert}. These methods reach strong accuracy, but each depends on a trained alignment component, on paired or simulated radar-text data, and on a particular model architecture, which makes them costly to build and difficult to move to a new backbone or sensor.

Another line of work avoids training and instead serializes sensor data into text that an off-the-shelf model can read. Penetrative AI shows that prompting alone lets a language model interpret textualized physical signals~\cite{penetrative_ai}, and HARGPT applies the same idea to zero-shot activity recognition from raw inertial streams~\cite{hargpt}. Closest to our setting, Shin et al. benchmark large language models on textualized mmWave point clouds through a question-answer interface and find that off-the-shelf models can reason about radar without any radar-specific training~\cite{shin2026mmwave}. In these systems the model is a passive reader of a fixed serialization; it cannot decide what to measure, recompute a feature, or retrieve a comparison when the initial evidence is insufficient. Shin et al. point to reasoning agents as an open direction, which is the direction we pursue.

The work nearest to ours in spirit makes the model active. RAGent performs training-free mmWave activity recognition by retrieving kinematically similar precedents and arbitrating among role-specialized reasoners~\cite{ragent}. It is agentic in the sense of multi-role deliberation, yet it resolves a single label from a closed set and never produces free-form text. \name{} departs on both points: it generates open-ended motion descriptions instead of selecting a label, and its agent reasons through explicit tool calls that load sequences, extract radar features, analyze joint motion, and retrieve examples, not by deliberating over retrieved cases.


\section{Methodology}
\label{sec:methodology}

\subsection{Overview and Problem Formulation}
\label{subsec:method_overview}

\begin{figure*}[t]
    \centering
    \includegraphics[width=1.0\linewidth]{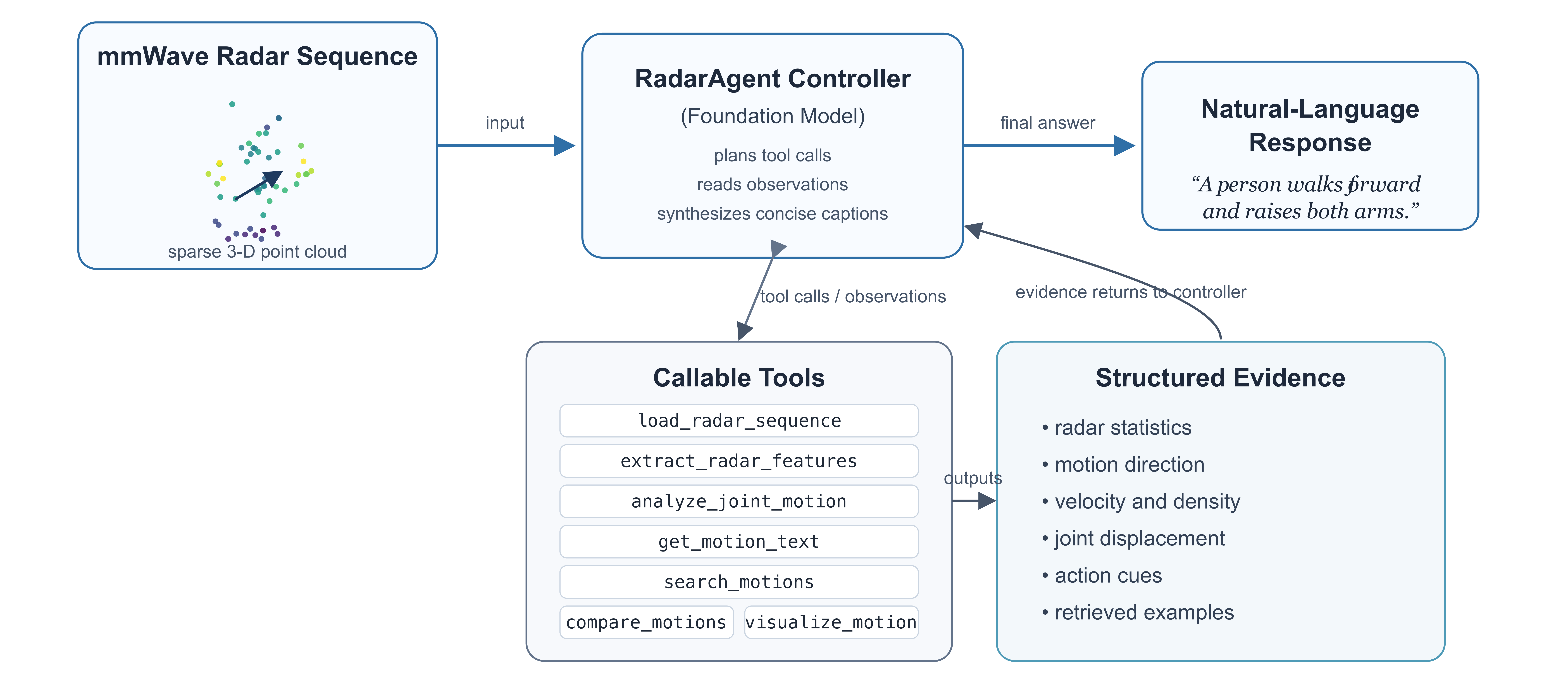}
    \caption{Overview of \name{}. A foundation-model controller calls radar-processing, motion-analysis, retrieval, comparison, and visualization tools, then synthesizes their structured outputs into a natural-language caption.}
    \Description{Pipeline diagram showing a millimeter-wave radar sequence flowing into a RadarAgent controller. The controller calls external radar, motion-analysis, retrieval, comparison, and visualization tools, receives structured evidence, and produces a natural-language response.}
    \label{fig:radaragent_overview}
\end{figure*}

We propose \name{}, an agentic framework for natural-language understanding of mmWave radar data. Instead of training a radar tokenizer or a radar-language multimodal encoder, \name{} exposes radar processing and motion analysis as callable tools and lets a foundation model actively query, interpret, and combine their outputs. This converts radar-language understanding from a specialized representation-learning problem into a modular, tool-grounded reasoning problem: radar processing, feature extraction, motion analysis, retrieval, and visualization are external tools, while the language model acts as a controller that decides which tools to call and how to synthesize their outputs into a response. Figure~\ref{fig:radaragent_overview} shows the pipeline.

We consider radar-based motion-to-text generation. Each input is a radar-derived motion sequence $x_i$ with identifier $m_i$, paired with one or more human-written descriptions; the goal is a short caption $\hat{y}_i$ that describes the activity, which we write as
\begin{equation}
    \hat{y}_i = f_{\theta}(x_i).
\end{equation}
Here $f_{\theta}$ is not a single end-to-end encoder-decoder but an agentic process built from a foundation model, a tool-selection policy $\pi_{\theta}$, and a tool set $\mathcal{T}$. The agent proceeds in a ReAct-style loop. Starting from empty evidence $E_0 = \emptyset$, at step $k$ the policy chooses an action from the tools or a stop decision, conditioned on the task prompt $p$ and the evidence gathered so far,
\begin{equation}
    a_k = \pi_{\theta}(p, E_{k-1}), \qquad a_k \in \mathcal{T} \cup \{\mathrm{stop}\}.
\end{equation}
If $a_k = t \in \mathcal{T}$, the tool is executed and its structured output $e_k$, such as motion direction, velocity, joint displacement, or a retrieved example, is appended to the evidence, $E_k = E_{k-1} \cup \{e_k\}$. The loop ends at the first step $K$ where $a_K = \mathrm{stop}$, and the model synthesizes the final caption from the accumulated evidence,
\begin{equation}
    \hat{y}_i = \mathrm{LLM}_{\theta}(p, E_K).
\end{equation}
We evaluate short-form captioning in the HumanML3D~\cite{Guo_2022_CVPR} style, but the same structure supports open-ended queries, such as asking what action is being performed or whether a sequence contains a fall. 


\subsection{Tool Suite}
\label{subsec:tool_design}

\name{} exposes seven tools that give complementary views of a sequence, from low-level signal access to high-level semantic analysis. Each tool takes a motion identifier or an intermediate result and returns a compact textual summary, which keeps outputs readable by the language model and inspectable by researchers, and lets individual radar routines be improved or replaced without retraining the model. The suite is layered by abstraction: loading and feature extraction expose signal-level measurements, joint-motion analysis adds kinematic structure, and retrieval and comparison bring in related examples, so the agent can build from raw sensing evidence toward action-level semantics.

\textbf{\texttt{load\_radar\_sequence}.}
This tool loads the radar-derived point-cloud sequence for a given motion identifier. It provides basic metadata such as the number of frames, available point-cloud samples, and sequence-level information. This is the first stage of grounding: before any interpretation is performed, the agent must access the actual sensing data associated with the query.

\textbf{\texttt{extract\_radar\_features}.}
This tool computes compact radar-derived features from the loaded sequence. These features summarize properties such as spatial spread, motion direction, velocity statistics, point density, and temporal variation. The purpose is to transform raw point-cloud data into an intermediate representation that is more useful for language-level reasoning. The tool presents interpretable motion statistics, so the LLM does not have to parse raw radar coordinates directly.

\textbf{\texttt{analyze\_joint\_motion}.}
This tool extracts higher-level kinematic cues from joint trajectories or joint-derived motion information. It identifies patterns such as vertical displacement, forward or backward movement, arm motion, leg motion, jumping cues, squatting cues, and other body-motion indicators. This stage bridges the gap between radar-level features and action-level semantics.

\textbf{\texttt{get\_motion\_text}.}
This tool retrieves available textual information associated with a motion sequence when such metadata is available. It can provide reference-style descriptions or related textual context. In the agentic workflow, this tool supports comparison between generated descriptions and known motion-language patterns.

\textbf{\texttt{search\_motions}.}
This tool searches for motion sequences that are similar to the current input. Retrieval enables the agent to compare the current sequence with known examples and can support future query tasks such as finding motions similar to the current one.

\textbf{\texttt{compare\_motions}.}
This tool compares two motion sequences or a target motion against retrieved candidates. It provides relative information about similarities and differences in motion direction, body movement, and temporal structure.

\textbf{\texttt{visualize\_motion}.}
This tool supports optional visualization of the motion sequence. Although not always needed for automatic caption generation, visualization is important for debugging, qualitative analysis, and human inspection. It also supports the long-term goal of building interactive radar-data analysis systems.

For each sequence, the agent starts from a prompt containing the motion identifier and follows a ReAct-style loop: at each step it reasons about what evidence is still missing, calls a tool, and observes the returned summary before deciding the next action, ending when it emits the caption. A typical trace loads the sequence, extracts radar features, and analyzes joint motion, then optionally retrieves or compares related motions before synthesizing the collected evidence into a description. The workflow is modular: the agent is not required to call every tool, and different experiments enable different subsets of tools to measure each one's contribution.

\subsection{Prompting}
\label{subsec:prompting}

The prompt is what turns a general foundation model into a radar-captioning agent, and it has three parts. The first is a role and task instruction: the model is told that it is analyzing a radar-derived human-motion sequence and that its task is to describe the observed activity in one concise, literal, HumanML3D-style sentence. The second part exposes the tool interface, listing each tool with its name and a short description of what it returns, and instructing the model to inspect the sequence with these tools and gather evidence before answering, so it does not simply guess from the identifier alone. The third part fixes the output style with two in-context examples that pair tool-derived evidence with a short reference-style caption, demonstrating the expected length, tense, and level of detail; the final answer is constrained to a single sentence, not a multi-sentence explanation.

\section{Evaluation}
\label{sec:results}

We evaluate \name{} on radar-based motion captioning. The evaluation compares against the reported \baseline{} baseline and several foundation-model configurations, studies the effect of tool availability through ablations, and analyzes whether flat feature prompting or lightweight supervised fine-tuning can replace agentic tool use. We also check whether the pilot results are stable at full scale.

\subsection{Experimental Setup}
\textbf{Dataset.}
We evaluate on a radar-derived motion-captioning benchmark constructed from HumanML3D. HumanML3D contains 14,616 human motion sequences and 44,970 natural-language descriptions, with each motion typically annotated by multiple HumanML3D-style captions. Following the RadarLLM data construction, each example in our setting is indexed by a HumanML3D motion identifier and is paired with either a pre-computed radar-derived point-cloud sequence or a motion sequence from which radar-like points can be synthesized. In our local processed split files, the dataset contains 23,384 training IDs, 1,460 validation IDs, and 4,384 test IDs; 17,126 motion IDs have corresponding radar-derived point-cloud files. The test set used in our experiments is drawn from the official HumanML3D \texttt{test.txt} split, after filtering out IDs for which neither radar-derived point clouds nor motion/joint data are available. Unless otherwise specified, we evaluate on the first 500 valid test examples under this fixed ordering. The same 500-example subset is used across model configurations to ensure controlled comparisons. 

\textbf{Baselines and model configurations.}
We use \baseline{} as the primary radar-language baseline because it is the closest prior system for generating human-motion captions from mmWave point-cloud sequences. We compare against the reported \baseline{} results rather than reimplementing the model. To test whether \name{} is backbone-agnostic, we evaluate two open-source Qwen3 backbones, Qwen3-8B and Qwen3-1.7B. We also compare Gemini 2.0 Flash with flattened plain-text feature context against Gemini 2.5 Pro with native tool calling, which lets us test whether active tool use provides benefits beyond static feature prompting. Finally, we include a Qwen3-8B LoRA supervised fine-tuning baseline to test whether small-scale adaptation on feature-caption pairs can replace inference-time tool use.

\textbf{Implementation.}
All local open-source model experiments were conducted on a single NVIDIA A100 GPU with 80GB memory. Qwen-based models were evaluated with thinking mode disabled, temperature 0.3, and a short generation budget to encourage concise HumanML3D-style captions. The primary \name{} configuration uses all seven tools in Section~\ref{sec:methodology}.

\textbf{Metrics.}
We evaluate generated captions against all human-written references for each motion sequence. We report lexical-overlap metrics, including ROUGE-1, ROUGE-L~\cite{rouge}, BLEU-1, BLEU-4~\cite{bleu}, METEOR~\cite{meteor}, and CIDEr~\cite{cider}, as well as semantic-similarity metrics, including BERTScore~\cite{bertscore} and SimCSE~\cite{simcse}. Because short motion captions contain strong language priors, we interpret n-gram scores together with semantic metrics and ablation results.

\begin{table*}[t]
\centering
\caption{Main benchmark comparison.}
\label{tab:main_results}
\small
\begin{tabular}{llrrrrrrrr}
\toprule
Method & Setup & n & R-1 $\uparrow$ & R-L $\uparrow$ & B-1 $\uparrow$ & B-4 $\uparrow$ & METEOR $\uparrow$ & BERTScore $\uparrow$ & SimCSE $\uparrow$ \\
\midrule
\baseline{} & Radar tokenization & -- & -- & 36.00 & \best{48.00} & \best{11.40} & \best{33.70} & 83.30 & -- \\
\name{} Qwen3-8B & Full agentic tools & 500 & 33.00 & 28.70 & 36.60 & 7.20 & 25.20 & 88.40 & \best{58.80} \\
\name{} Qwen3-1.7B & Full agentic tools & 500 & \best{40.16} & \best{39.56} & 29.18 & 10.92 & 25.37 & \best{90.66} & 55.68 \\
Feature Prompting Gemini 2.0 Flash & Plain-text features & 500 & 29.76 & 26.31 & 33.10 & 4.81 & 18.46 & 88.45 & 54.44 \\
\name{} Gemini 2.5 Pro & Full agentic tools & 500 & 37.35 & 36.46 & 34.77 & 8.42 & 25.72 & 89.65 & 55.62 \\
\bottomrule
\end{tabular}
\end{table*}

\subsection{Main Benchmark Results}

\begin{table*}[t]
\centering
\caption{Tool ablation results (Qwen3-8B, 500 test samples).}
\label{tab:ablation}
\small
\begin{tabular}{llrrrrrrrr}
\toprule
Exp. & Tools Available & R-1 $\uparrow$ & R-L $\uparrow$ & B-1 $\uparrow$ & B-4 $\uparrow$ & METEOR $\uparrow$ & CIDEr $\uparrow$ & BERTScore $\uparrow$ & SimCSE $\uparrow$ \\
\midrule
A1 & No tools & 36.63 & 35.86 & 39.72 & 10.29 & 28.42 & 0.19 & 89.53 & 53.21 \\
A2 & Radar load only & 29.16 & 23.59 & 32.64 & 4.10 & 19.86 & 0.17 & 88.06 & 55.41 \\
A3 & Radar features & 28.01 & 22.68 & 31.66 & 3.71 & 20.20 & 0.12 & 87.60 & 52.87 \\
A4 & Radar + joints & 28.97 & 24.13 & 32.94 & 4.35 & 20.30 & 0.18 & 88.11 & 55.82 \\
A5 & All tools & 32.47 & 28.21 & 36.27 & 6.83 & 24.76 & 0.29 & 88.46 & 58.64 \\
A6 & Joints only & 28.93 & 23.93 & 32.72 & 4.22 & 20.17 & 0.17 & 88.18 & 55.67 \\
\bottomrule
\end{tabular}
\end{table*}

We first evaluate whether tool-based radar reasoning can achieve competitive captioning performance without radar-token pretraining. Table~\ref{tab:main_results} compares \name{} with the reported \baseline{} numbers and foundation-model variants.

The strongest configuration is Qwen3-1.7B with the full tool suite, which reaches 39.56 ROUGE-L and 90.66 BERTScore, matching or exceeding the reported \baseline{} numbers on ROUGE-L and BERTScore. \baseline{} remains stronger on BLEU-1 and METEOR, suggesting a better lexical match to the reference distribution. Because implementation details and evaluation protocols may differ, we interpret this comparison as evidence of competitiveness, not a fully controlled head-to-head evaluation.

A second finding is that Qwen3-1.7B outperforms Qwen3-8B under the same full-tool setting. This suggests that scale alone is not decisive for short HumanML3D-style captions; the smaller model appears to follow the terse, literal output style more closely. The Gemini comparison further suggests that active tool use is beneficial: Gemini 2.5 Pro with native tool calling substantially improves over Gemini 2.0 Flash with flat feature prompting.

\subsection{Tool Ablation Study}

To measure how much each tool contributes, we evaluate the agent with different subsets of the tool suite enabled, using Qwen3-8B on 500 test samples. The configurations range from no tools (A1) to the full suite (A5), with intermediate settings that add radar loading, radar features, and joint-motion analysis in turn (Table~\ref{tab:ablation}).

The no-tool baseline (A1) achieves the highest ROUGE, BLEU, METEOR, and BERTScore despite having no radar access. We do not interpret this as stronger radar understanding. Instead, it shows that HumanML3D-style captions contain strong language priors: many references are short, repetitive, and action-template-like, so a language model can produce plausible generic captions that overlap with the references without being grounded in the sensor sequence.

The full-tool agent shows its advantage on the metrics that better reflect semantic consistency and corpus-level specificity. A5 obtains the best CIDEr and SimCSE scores, improving SimCSE from 53.21 to 58.64 and CIDEr from 0.19 to 0.29 over the no-tool setting. This supports our main evaluation claim: standard n-gram captioning metrics alone are insufficient for radar-language understanding, and tool use should be evaluated with grounding-oriented measures in addition to lexical overlap.

\subsection{Additional Analyses}

We run two further checks. First, to test whether lightweight supervised adaptation can replace inference-time tool use, we fine-tune Qwen3-8B with LoRA on 999 feature-caption pairs. The LoRA configuration uses rank 16, alpha 32, dropout 0.05, three epochs of training, and greedy decoding at evaluation. Second, to confirm that the main findings are not artifacts of sample size, we compare 50-sample pilot runs with the full 500-sample evaluations.

\begin{table}[t]
\centering
\caption{LoRA supervised fine-tuning results.}
\label{tab:lora}
\small
\begin{tabular}{lrrrr}
\toprule
Method & R-L$\uparrow$ & METEOR$\uparrow$ & BERT$\uparrow$ & SimCSE$\uparrow$ \\
\midrule
Qwen3-8B fullagent & \best{28.70} & \best{25.20} & 88.40 & \best{58.80} \\
Qwen3-8B LoRASFT & 27.45 & 17.72 & \best{88.83} & 47.48 \\
\bottomrule
\end{tabular}
\end{table}

\begin{table}[t]
\centering
\caption{Pilot (50-sample) versus full (500-sample) evaluations for Qwen3 models.}
\label{tab:pilot_full}
\small
\begin{tabular}{lrrrr}
\toprule
Setting & n & R-L $\uparrow$ & B-4 $\uparrow$ & BERTScore $\uparrow$ \\
\midrule
Qwen3-8B pilot & 50 & 28.94 & 6.46 & 88.31 \\
Qwen3-8B full & 500 & 28.70 & 7.20 & 88.40 \\
Qwen3-1.7B pilot & 50 & 37.47 & 10.15 & 90.29 \\
Qwen3-1.7B full & 500 & \best{39.56} & \best{10.92} & \best{90.66} \\
\bottomrule
\end{tabular}
\end{table}

Table~\ref{tab:lora} shows that small-scale LoRA SFT does not replace agentic tool use. Although BERTScore increases slightly, ROUGE-L, METEOR, and especially SimCSE drop, suggesting overfitting to narrow caption patterns. Table~\ref{tab:pilot_full} shows that 50-sample pilot trends are stable at 500 samples, increasing confidence that the Qwen3-1.7B improvement is not caused by sampling noise.

In general, the evaluation supports two conclusions. First, tool-based radar-language reasoning can achieve competitive semantic performance without radar-token pretraining. Second, standard captioning metrics alone are insufficient for grounded sensing tasks, because language-only baselines can score well without observing radar data.

\section{Limitations and Future Work}
\label{sec:limitations_future_work}

\name{} is an initial step toward natural-language interfaces for privacy-aware radar sensing, but several limitations remain. First, our evaluation focuses on short-form motion captioning, which is useful for controlled benchmarking but narrower than the broader goal of querying, summarizing, and searching large sensing archives. Second, the current evaluation still relies heavily on automatic captioning metrics; as the no-tool baseline shows, these metrics can reward plausible but ungrounded descriptions. Third, the agent does not yet explicitly verify every generated phrase against tool outputs. Finally, the experiments cover a limited set of radar-derived motion data, and API-based runs are constrained by latency and rate limits.

These limitations motivate four future directions. The most immediate is human evaluation of grounding: annotators should compare the no-tool baseline, the full agent, and tokenizer-based systems on motion correctness, omitted evidence, and hallucination. A second direction extends the interface from captioning to interactive queries, such as asking whether the person fell or requesting similar motions. A third direction targets healthcare and rehabilitation, where privacy-aware radar summaries could help clinicians review activity and track movement over time. A fourth direction is to scale evaluation across more sensors, environments, users, and activity classes, enabling cleaner comparisons between tool-based reasoning, fine-tuning, and specialized multimodal training.

\section*{Acknowledgment}
This research was supported by the Digital Life Initiative at Cornell Tech. Computing resources were provided by the Ubiquitous Computing Lab at Cornell Tech.

\bibliographystyle{ACM-Reference-Format}
\bibliography{ref}
\appendix
\end{document}